\documentclass[11pt,letterpaper]{article}
\newcommand*{\AuthorNames}{Hua Qu, Yifan Li, Xiaodong Yuan, Jihong Zhao, and Zhaodong Wang}
\newcommand*{\AuthorAffiliations}{Xi'an Jiaotong University, Xi'an, China}
\newcommand*{\CorrespondingAuthor}{Yifan Li}
\newcommand*{\CorrespondingEmail}{4123158005@stu.xjtu.edu.cn}
\newcommand*{\layoutbreak}{\par\ifdim\pagetotal>.85\textheight\newpage\fi}
\newcommand{\TitleFirst}{Length Feedback and Reversed Sample Rankings}
\newcommand{\TitleSecond}{in Direct Preference Optimization}
\newcommand{\PaperTitle}{\TitleFirst\space\TitleSecond}
\title{\PaperTitle}
\author{\AuthorNames\\\AuthorAffiliations}
\date{}

\usepackage[T1]{fontenc}
\usepackage[utf8]{inputenc}
\usepackage{lmodern}
\usepackage[letterpaper,margin=1in,
            headheight=14pt,headsep=15pt,footskip=25pt]{geometry}
\usepackage{microtype,amsmath,amssymb,amsthm,booktabs,graphicx,xcolor}
\usepackage{titlesec,caption,fancyhdr}
\usepackage[numbers,sort&compress]{natbib}
\usepackage{xurl}
\usepackage[unicode,colorlinks=true,bookmarksnumbered=true,breaklinks=true]{hyperref}
\definecolor{ink}{HTML}{182F43}
\definecolor{blue}{HTML}{235F91}
\definecolor{teal}{HTML}{00796F}
\definecolor{rust}{HTML}{B94B21}
\definecolor{plum}{HTML}{844A80}
\definecolor{slate}{HTML}{4E6475}
\definecolor{grid}{HTML}{DFE5EA}
\hypersetup{pdftitle={\PaperTitle},pdfauthor={\AuthorNames},
  pdfsubject={Preference learning with label noise},citecolor=teal,linkcolor=blue,urlcolor=blue}
\fancypagestyle{opening}{\fancyhf{}\fancyfoot[C]{\small\thepage}}
\titleformat{\section}{\large\bfseries\color{ink}}{\thesection}{.65em}{}
\titleformat{\subsection}{\normalsize\bfseries\color{ink}}{\thesubsection}{.65em}{}
\titlespacing*{\section}{0pt}{10pt plus 2pt minus 2pt}{4pt}
\titlespacing*{\subsection}{0pt}{8pt plus 2pt minus 2pt}{3pt}
\newcommand{\lead}[1]{\par\smallskip\noindent\textbf{#1.}\enspace}
\newcommand{\E}{\mathbb{E}}
\newcommand{\Var}{\operatorname{Var}}
\newcommand{\sg}{\operatorname{sg}}
\newcommand{\Dr}{\mathrm{Dr}}
\newcommand{\SDR}{\mathrm{SDR}}
\newcommand{\lh}{\widehat{\lambda}}

\newcommand{\db}{d_{H}^{\star}}
\newcommand{\dm}{d_{M}^{\star}}
\newcommand{\secref}[1]{Section~\ref{#1}}
\newcommand{\eqn}[1]{Eq.~\eqref{#1}}
\newtheorem{proposition}{Proposition}
\renewenvironment{abstract}
  {\par\addvspace{11pt}\small\noindent\textbf{\color{ink}\abstractname.}\enspace\ignorespaces}
  {\par}
\begin{document}
\frenchspacing
\setlength{\abovedisplayskip}{6pt plus 2pt minus 2pt}
\setlength{\belowdisplayskip}{6pt plus 2pt minus 2pt}
\setlength{\abovedisplayshortskip}{3pt plus 1pt}
\setlength{\belowdisplayshortskip}{4pt plus 1pt}
\thispagestyle{opening}
\begingroup
\centering
{\fontsize{18}{21}\selectfont\bfseries\color{ink}\TitleFirst\\[1pt]\TitleSecond\par}
\vspace{7pt}
{\large\AuthorNames\par}
\vspace{2pt}
{\normalsize\AuthorAffiliations\par}
{\small\color{slate}Correspondence to \CorrespondingAuthor{} at
  \href{mailto:\CorrespondingEmail}{\CorrespondingEmail}\par}
\endgroup
\begin{abstract}
Even when its inputs distinguish flipped from intact preference pairs, a meta-learner may assign more weight to the flips. We observe this reversal in direct preference optimization (DPO) for summarization under injected label noise. Among pairs whose observed labels favor the shorter summary, the implicit reward margin supplied to a two-network model ranks intact pairs above flips with an AUC of 0.739, whereas the learned weights yield only 0.261. A supervised outer loss can reward this reversal: when it favors shorter responses, a flipped label that conflicts with the policy can exert a particularly strong push toward brevity. In Dr.DPO, by contrast, a length component can reverse the input-margin ranking. We derive a negative-feedback law along the length coordinate and quantify how adaptive weights attenuate it. In Llama~2 7B experiments with 30\% label noise, removing the fitted length component from the weighting score (SDR) raises weight AUC from 0.266 to 0.687 among pairs originally labeled in favor of brevity. Aligning the outer length equilibrium with recent training (SH1-Align) yields 0.742 among observed preferences for brevity, compared with 0.458 for a shared-network baseline. Against a common reference, SDR and SH1-Align improve win rates over their respective baselines by 8.66 and 8.85 percentage points.
\end{abstract}

\section{Introduction}\label{sec:intro}
Consider two summary comparisons in the same training batch. In each, the chosen summary is three tokens shorter than its alternative. The first pair retains the original annotation; in the second, we exchange the chosen and rejected summaries. Although the policy assigns the intact pair a higher implicit reward margin, a network that observes these margins gives the flipped pair \emph{more} weight.

This example comes from step 2,401 of a two-network DPO run. Over steps 2,401--2,900, we found 461 within-batch comparisons between intact and flipped preferences for shorter summaries, matched exactly by token gap. The margin ranked the intact pair higher in 344 cases. \textbf{In 340 of those 344 cases, the learned weight reversed that ordering.} Why would a network give more weight to precisely the labels that its input flags as suspect?

The answer lies in the training objective. A policy that favors longer summaries may strongly disagree with a flipped label that calls for brevity. This disagreement makes the label look suspect but also gives it a large DPO residual. In a one-dimensional model, upweighting that pair pushes the policy toward brevity and can reduce a supervised outer loss. The same example can therefore appear unreliable as a preference yet valuable as an update.

The opposite flip exposes a second failure mode in methods that weight pairs directly by the implicit reward margin. Suppose the original annotation favors a concise summary but the observed label favors its longer alternative. A policy that rewards length can agree confidently with this error. A rule that assigns larger weights to larger margins may then preserve a ranking already wrong at its input.

Prior work links response length to human feedback, reward estimates, and the outputs of trained policies~\cite{stiennon2020summarize,singhal2024long,park2024disentangling}. We study how length affects the weight assigned to each training pair in DPO~\cite{rafailov2023dpo}. We distinguish pairs that favor brevity under the original annotation from those that favor it under the observed label. An additional reward per token affects the first comparison even when the length gaps are equal. In the second comparison, its direct effect cancels at equal gaps, yet the learning objective can still favor a flip. This distinction determines which component of each method we modify.

\section{Related Work}\label{sec:related}
\lead{Length in preference learning}
Response length influences reward predictions, policy behavior, and evaluator judgments~\cite{singhal2024long,park2024disentangling,dubois2024length}. R-DPO adds a signed length term to the preference logit~\cite{park2024disentangling}. SimPO averages log probabilities across tokens~\cite{meng2024simpo}, whereas SamPO subsamples token contributions~\cite{lu2024sampo}. Other work calibrates reward scores after training~\cite{huang2025calibration} or isolates a linear length contribution for data selection~\cite{zhang2026selection}. Moya et al.~\cite{moya2026spurious} study initial drift and joint equilibria in a linearized population model. We instead vary a single length coordinate at recorded policy states and examine how the sample weights respond.

\lead{Robust preference optimization}
The rDPO loss corrects for symmetric random flips~\cite{raychowdhury2024rdpo}, whereas FA-DPO models instance-dependent flips~\cite{xu2026fadpo}. Dr.DPO changes how pairwise losses are aggregated~\cite{wu2025drdpo}. ROPO combines a robust loss with filtering and resampling~\cite{liang2025ropo}, and MWPO uses both a margin score and a length factor~\cite{xu2025mwpo}. DICE adjusts rewards for labeling~\cite{chen2025dice}, while SeRA uses margins to select pairs~\cite{ko2025sera}. Evidence of length-dependent corruption~\cite{cho2026gapo} and below-chance flip detection on some difficult pairs~\cite[Table~19]{cho2026plcdpo} motivates a closer examination of where a ranking first fails. We therefore compare the score entering a weighting rule with the weight produced by that rule.

\lead{Learning to weight examples}
Supervised validation gradients can guide individual example weights~\cite{ren2018reweight}, a shared weighting function~\cite{shu2019metaweight}, or functions specialized by class frequency~\cite{shu2023cmw}. For preference data, \emph{Aligner, Diagnose Thyself} combines intrinsic feedback signals under a supervised outer objective~\cite{li2026aligner}. PACMR-DPO learns weights by enforcing consistency under prompt augmentation~\cite{qu2026pacmr}. MetaPO uses temporal features and adds a margin-preservation term to the outer objective~\cite{li2026metapo}. We examine a specific incentive that arises when the training and supervised batches favor different changes in response length.

\section{Linear Length Decomposition}\label{sec:length}
\subsection{Separating length from the reward margin}
For prompt $z_i$, let $y_i^+$ and $y_i^-$ denote the responses chosen and rejected under the \emph{observed} label. We count only response tokens scored by the loss, including any scored end token, and let $n_i^\pm$ denote these counts. Given a fixed reference policy $\pi_{\rm ref}$, define
\begin{equation}
 R_\theta(z,y)=\beta\log\frac{\pi_\theta(y\mid z)}{\pi_{\rm ref}(y\mid z)},\qquad
 m_i=R_\theta(z_i,y_i^+)-R_\theta(z_i,y_i^-),\qquad x_i=n_i^+-n_i^- .
 \label{eq:margin}
\end{equation}
Thus, $x_i<0$ when the observed label favors the shorter response. The Bradley--Terry probability of the observed order is $p_i=\sigma(m_i)$~\cite{bradley1952rank,rafailov2023dpo}. Let $q_i=1-p_i$ and $\ell(m_i)=-\log p_i$. If $\E_D$ denotes the empirical mean over pairs in $D$ and the nonnegative weights $w_i$ are fixed, then
\begin{equation}
 -\nabla_\theta\E_D[w_i\ell(m_i)]=\E_D[c_i\nabla_\theta m_i],
 \qquad c_i=w_iq_i .
 \label{eq:coef}
\end{equation}
A low margin gives a pair a large residual $q_i$. Thus, even at equal weight, a suspect label can exert a strong influence.

Following linear models of length effects~\cite{zhang2026selection,huang2025calibration}, we fit a slope through the origin on a set $H$ of scored pairs. For any pair $i$, write
\begin{equation}
 \lh_H=\frac{\sum_{j\in H}x_jm_j}{\sum_{j\in H}x_j^2},
 \qquad s_i=m_i-\lh_H x_i,\qquad m_i=s_i+\lh_H x_i .
 \label{eq:projection}
\end{equation}
We set $\lh_H=0$ when the denominator vanishes. On $H$, the residual score $s$ is orthogonal to $x$ but can retain nonlinear length effects, content, and difficulty. Exchanging the responses reverses both $x_i$ and $m_i$. At a fixed policy state, this leaves the fit unchanged even if only a subset of labels is exchanged. Training on those labels can still alter later policy states.

\subsection{Initial length force}
How strongly does the loss favor an increase in reward per token? An extra reward $d$ per scored token changes the margin to $m_i(d)=m_i+d x_i$. Let $p_i(d)=\sigma(m_i(d))$ and $q_i(d)=1-p_i(d)$. We define the \emph{length force} as the descent direction along $d$:
\begin{equation}
 F_D(d;w)=-\partial_d\E_D[w_i\ell(m_i+d x_i)]
          =\E_D[w_i x_i q_i(d)] .
 \label{eq:force}
\end{equation}
A positive force favors lengthening along this coordinate. We omit $w$ for unit weights. At the reference policy, every margin is zero, so ordinary DPO begins with
\begin{equation}
 F_D(0)\big|_{m=0}=\tfrac12\E_D[x_i].
 \label{eq:initial}
\end{equation}
A few preferences for much longer responses can outweigh many preferences for slightly shorter ones. Gap magnitudes therefore matter even before the first update.

\subsection{Negative feedback and the length equilibrium}
As the reward per token increases, a preference for a longer response becomes easier to satisfy, so its positive contribution to the force shrinks. Conversely, a preference for a shorter response becomes harder to satisfy, so its negative contribution grows in magnitude.

\begin{proposition}[Negative feedback at fixed weights]\label{prop:feedback}
If at least one positively weighted pair has $x_i\ne0$, the force decreases strictly with $d$. If both signs of $x$ occur with positive weight, the force has a unique finite zero $d_D^\star$ with the same sign as $F_D(0;w)$.
\end{proposition}
\begin{proof}
Differentiating \eqn{eq:force} gives
\begin{equation}
 F_D'(d;w)=-\E_D[w_i x_i^2 p_i(d)q_i(d)]<0 .
 \label{eq:fixedslope}
\end{equation}
As $d\to-\infty$, the force approaches $\E_D[w_i\max(x_i,0)]$; as $d\to+\infty$, it approaches $\E_D[w_i\min(x_i,0)]$. When both signs of $x$ occur with positive weight, these limits have opposite signs, so continuity and strict monotonicity establish the claim.
\end{proof}

The fitted coefficient $\lh_H$ describes the current margins. The \emph{length equilibrium} $d_D^\star$ measures the additional displacement needed to balance the force. It depends on the recorded scores, examples, and weights, all of which can change during training. Equation~\eqref{eq:fixedslope} therefore does not imply monotonic convergence across training steps.

\section{Margin-Based Reweighting}\label{sec:margin}

\subsection{Weights based on the implicit reward margin}
A common way to downweight suspect labels is to trust preferences the policy already favors. We study rules that assign weights through a positive, increasing function $g$ of the implicit reward margin. For a group $C$ with mean $\bar v_C=|C|^{-1}\sum_{i\in C}v_i$, write
\begin{equation}
 w_i=\frac{g(m_i)}{\overline{g(m)}_C},\qquad
 L_{g,C}=\E_C[\sg(w_i)\ell(m_i)] .
 \label{eq:marginrule}
\end{equation}
The stop-gradient operator $\sg$ holds the entire weight fixed during the policy update.

At the level of the policy gradient, Dr.DPO~\cite{wu2025drdpo} belongs to this family. Its objective at temperature $\beta'>0$ and the resulting normalized masses are
\begin{equation}
 L_{\Dr,C}=-\beta'\log\!\left(\overline{p^{1/\beta'}}_C\right),\qquad
 \pi_i=\frac{p_i^{1/\beta'}}{\sum_{j\in C}p_j^{1/\beta'}} .
 \label{eq:dr}
\end{equation}
Direct differentiation gives $-\nabla_\theta L_{\Dr,C}=\sum_{i\in C}\pi_i q_i\nabla_\theta m_i$. Thus, $g(m)=\sigma(m)^{1/\beta'}$ and $w_i=|C|\pi_i$ in \eqn{eq:marginrule} yield the same policy gradient. At $\beta'=1$, the weight is $p_i/\bar p_C$. This equivalence requires the same group $C$ and detachment of the entire weight, including its denominator.

\subsection{How adaptive weights weaken negative feedback}
Weights held fixed during one update can change when the model is rescored. As the length reward increases, the weight assigned to a long-preference pair increases relative to that assigned to a short-preference pair within the same normalization group. This response can counteract the decline in force from \secref{sec:length}. For Dr.DPO, we can calculate the offset exactly.

\begin{proposition}[Response of Dr.DPO weights]\label{prop:variance}
Let $G_i=x_i q_i(d)$ and $J_i=x_i^2p_i(d)q_i(d)$. If $\pi$ is recomputed from $m(d)$ at each displacement, then $F_{\Dr,C}(d)=\E_\pi G$ satisfies
\begin{equation}
 F_{\Dr,C}'(d)=
 \underbrace{-\E_\pi J}_{\text{current weights held fixed}}
 +\underbrace{\frac{1}{\beta'}\Var_\pi(G)}_{\text{response of the weights}} .
 \label{eq:variance}
\end{equation}
\end{proposition}
\begin{proof}
We have $G_i'=-J_i$ and $(\log p_i)'=G_i$. Differentiating the normalized masses gives $\pi_i'=\pi_i(G_i-\E_\pi G)/\beta'$. The product rule gives \eqn{eq:variance}.
\end{proof}

The curvature identity for exponentially tilted losses~\cite[Lemma~2]{li2023tilted} therefore yields a nonnegative offset to the fixed-weight slope and can even reverse its sign. Comparison with \emph{uniform} DPO also involves $\E_C J-\E_\pi J$, which can have either sign. At zero margins, all weights coincide. For $\beta'=1$,
\begin{equation}
 F_{\mathrm{DPO},C}'(0)=-\tfrac14\overline{x^2}_C,\qquad
 F_{\Dr,C}'(0)=-\tfrac14(\bar x_C)^2 .
 \label{eq:zeromargin}
\end{equation}
Two gaps of equal magnitude and opposite sign yield a zero slope under Dr.DPO, even though each pair contributes negative feedback under DPO. For a general $g$, the weight response depends on its logarithmic derivative. We test the variance prediction specifically for Dr.DPO.

\subsection{When the margin already favors a flip}\label{sec:two}
A positive length component changes which labels appear reliable. Consider an intact preference $N$ for the shorter response. Which flipped preference $F$ should we compare it with? In the \emph{original-short} group, both original annotations favored brevity, so $F$ favors length after the flip. In the \emph{observed-short} group, both observed labels favor brevity, so $F$ originally favored length. With $a_i=|x_i|$ and a shared slope, \eqn{eq:projection} gives
\begin{equation}
 m_N-m_F=
 \begin{cases}
 s_N-s_F-\lh(a_N+a_F), & \text{original short},\\
 s_N-s_F-\lh(a_N-a_F), & \text{observed short}.
 \end{cases}
 \label{eq:twoshort}
\end{equation}
Here, the scored lengths agree with the respective categories. In the first comparison, a residual advantage $0<s_N-s_F<\lh(a_N+a_F)$ is erased and reversed. The gaps add because the flip changes the sign of $x$. For originally long preferences, the length term instead favors the intact pair. An increasing $g$ preserves these rankings within $C$, although different denominators can alter the order across groups.

\subsection{SDR changes the weighting score}
The first line of \eqn{eq:twoshort} suggests removing the fitted length contribution before computing a weight. We call this intervention \textbf{SDR}. Let $H_t$ contain pre-update records from up to 100 preceding batches with completed policy updates. Using \eqn{eq:projection}, set
\begin{equation}
 s_i=m_i-\lh_{H_t}x_i,\qquad
 w_i^{\SDR}=\frac{g(s_i)}{\overline{g(s)}_C},\qquad
 L_{\SDR,C}=\E_C[\sg(w_i^{\SDR})\,\ell(m_i)] .
 \label{eq:sdr}
\end{equation}
The history is initially empty, with $\lh_{H_t}=0$. SDR retains every pair, its observed label, its normalization group, and the original residual $q_i$ in the policy update. Computing the weights requires no clean meta-batch, flip indicators, noise-rate estimate, or auxiliary reward model. We evaluate SDR with the Dr.DPO rule $g=\sigma$.

\section{Meta-Learned Reweighting}\label{sec:meta}
\subsection{What a supervised outer loss rewards}
In the second line of \eqn{eq:twoshort}, equal observed gaps cancel the length term. Why, then, would a network still reverse a correct ranking? It learns how much to weight a pair from how the resulting update affects a supervised loss. A flipped pair can pass this test even when the network has enough information to identify the flip.

We group the training batch $B$ by observed length direction $r$. A network with parameters $\phi$ maps policy features, including the margin, to a positive score $h_i$. Normalizing within each group $B_r$ gives the pair weight and defines a virtual policy update:
\begin{equation}
 w_i(\phi)=h_i/\bar h_{B_r},\qquad
 \theta^+(\phi)=U\!\left(\theta,\nabla_\theta\E_B[w_i(\phi)\ell(m_i)]\right).
 \label{eq:virtual}
\end{equation}
The update operator $U$ uses the current policy and optimizer state. We evaluate $\theta^+$ on supervised pairs $M$ using the outer objective $\E_M[\ell(m_j^+(\phi))]$. We detach the policy features supplied to $h$ and differentiate through the virtual update and weight normalization. After updating $\phi$, we recompute the weights for the actual policy update.

\subsection{A conflict even at identical length gaps}\label{sec:conflict}
Return to the two examples from the introduction. Both had $x=-3$: the intact and flipped pairs had margins of $0.006$ and $-0.274$, and weights of $0.906$ and $0.982$, respectively. Why favor the flip? Before batch averaging, its force toward brevity per unit weight was $3\times 0.568$, versus $3\times 0.498$ for the intact pair.

More generally, compare an intact pair $N$ and a flipped pair $F$ with $x_N=x_F=x$. Suppose $m_N>m_F$, so $q_N<q_F$. Move a small weight $\epsilon$ from $F$ to $N$ while preserving the group total. The inner force changes by
\begin{equation}
 \Delta F_B=\frac{\epsilon}{|B|}\,x(q_N-q_F) .
 \label{eq:transfer}
\end{equation}
For $x<0$, this quantity is positive. Upweighting the more reliable pair weakens the stronger push toward brevity.

To isolate this incentive, let the virtual step move only along the length coordinate by $d^+=\eta F_B(0;w)$, with $\eta>0$. Measuring $d$ from the current policy, the first-order outer-loss change is $-\eta F_M(d^+)\Delta F_B$. If the outer objective favors shorter responses, $F_M(d^+)<0$, so the transfer \emph{increases} that loss. For $x>0$, the sign reverses. A network rewarded for stronger shortening thus has an incentive to favor large values of $-xq_i$. Its derivative with respect to $m_i$ is $x p_iq_i$: negative on the short side and positive on the long side. We test these signs in trained networks.

\subsection{When the two length equilibria disagree}
To quantify this conflict, take the virtual candidate as the origin of the outer displacement. We compare the length changes favored by the previous 100 training batches $H_t$ and by the supervised batch $M$. Their equilibria satisfy
\begin{equation}
 F_{H_t}(\db;w)=0,\qquad F_M(\dm)=0 .
 \label{eq:roots}
\end{equation}
History uses recorded pre-update margins and actual weights across policy states. By Proposition~\ref{prop:feedback}, if $\dm<0<\db$, the outer loss rewards shortening while recent training favors lengthening. More generally, the two forces oppose each other between distinct roots. Aligning the roots removes this interval of disagreement.

\layoutbreak
\subsection{SH1-Align matches the outer equilibrium to recent training}
For a shared weighting network, we shift the outer margins by the difference between the two equilibria. The resulting method, \textbf{SH1-Align}, uses the outer objective
\begin{equation}
 \delta=\sg(\dm-\db),\qquad
 L_{\rm align}(\phi)=\E_M\!\left[\ell\!\left(m_j^+(\phi)+\delta x_j\right)\right].
 \label{eq:align}
\end{equation}
Holding $\delta$ fixed gives $F_{\rm align}(d)=F_M(d+\delta)$ and hence $F_{\rm align}(\db)=0$. The forces now share a sign on either side of the root. They can still differ in magnitude, and the current batch can disagree with the historical target. Gradients through the candidate margins remain active.

For example, when $\dm<0<\db$, the shift is negative: it raises outer margins for short preferences and lowers them for long preferences. This reduces pressure to reward a pair merely for pushing the policy toward brevity.

\lead{Predicting the outer shift from past margins and current lengths}
The shifted roots coincide by construction. To test whether the fitted length component transfers to the outer batch, we predict the shift \emph{without observing candidate margins}. Let $d_M^0$ solve $\E_M[x_j\sigma(-d_M^0 x_j)]=0$ using only outer lengths. Substituting $m_j^+\approx\lh_{H_t}x_j$ into the unshifted outer force yields
\begin{equation}
 \widehat d_M^\star=d_M^0-\lh_{H_t},\qquad
 \widehat\delta=\widehat d_M^\star-\db .
 \label{eq:predictmeta}
\end{equation}
Here, the fitted slope uses unweighted history, whereas $\db$ uses recorded weights. Training uses the measured roots in \eqn{eq:roots}; the prediction separately tests the decomposition.

\section{Experiments}\label{sec:exp}
\lead{Training}
We use TL;DR summarization comparisons~\cite{stiennon2020summarize,openai2020comparisons,trl2024tldr} and a fixed Llama~2 7B model obtained by supervised fine-tuning~\cite{meta2023llama2card} as the reference policy. All runs share 100 initial steps of ordinary DPO on IDN30. From steps 101 through 2,901, they process the same 89,632 training positions in batches of 32, using either original or IDN30 labels. We use seed 42, $\beta=0.1$, rank-16 LoRA~\cite{hu2022lora} with scale 32 and no dropout, Adam moments $(0.9,0.95)$, gradient-norm clipping at 1, and a cosine schedule peaking at $5\times10^{-6}$.

\lead{IDN30}
We inject instance-dependent noise. Let $a$ be the absolute score gap from a 6.9B summarization reward model and $T$ the median nonzero gap. With $h=\exp(-a/T)$, the base flip probability is $0.30+0.15h$ for originally short preferences and $0.10+0.10h$ for originally long ones. We break length ties by hash and apply a shared log-odds offset calibrated to a mean probability of 0.30 after clipping to $[0.01,0.49]$. Pair-ID-seeded draws flip 26,865 labels: 16,627 originally short, 9,380 originally long, and 858 tied.

\lead{Ranking}
Within each batch and length group, AUC measures how often an intact pair scores above a flipped pair, with half credit for ties. We weight batches containing both classes equally and skip the rest. We exclude pairs tied in original or scored length and retain the actual training denominators. Original groups follow the annotation; observed groups follow the sign of $x$. We call a ranking reversed when its AUC is below 0.5. Tables report AUC over steps 2,401--2,900. We also track 28 disjoint 100-step windows from step 101 through 2,900. Forces use all pairs.

\lead{Generation}
At step 2,901, we greedily decode 800 prompts with a 4,096-token input limit and a 128-token generation limit. Each candidate is compared with the same frozen summaries from original-label DPO. The judge (\texttt{gpt-6.1-sol}, temperature zero) sees the title, post, and both summaries in each order. Win rates assign half credit to split decisions over 797 prompts with valid paired judgments. For differences against this common reference, we jointly resample the 720 source posts 20,000 times to obtain paired percentile intervals.

\layoutbreak
\subsection{Three tests of the length decomposition}\label{sec:tests}
\begin{figure}[!htbp]
\centering
\includegraphics[width=\linewidth,trim={0bp 6bp 0bp 9bp},clip]{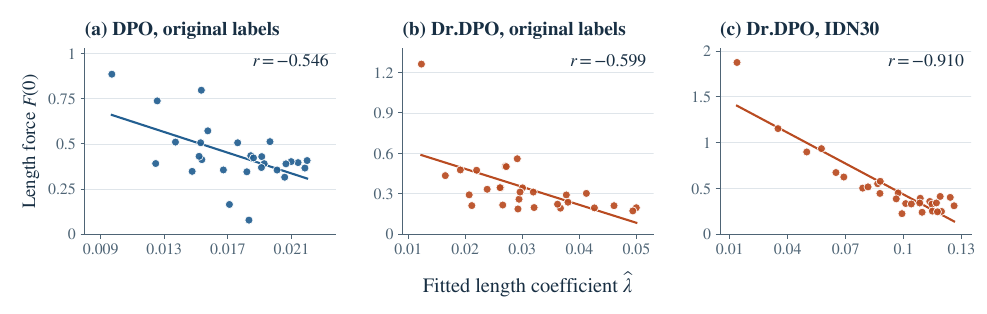}
\caption{\textbf{Larger length coefficients coincide with weaker pressure to lengthen.}
Each point pairs a fitted slope with the mean force under the actual training weights in the same 100-step window. Lines show least-squares fits across 28 disjoint windows. Axis scales differ across panels.}
\label{fig:feedback}
\end{figure}

\lead{Negative length feedback}
Setting all margins to zero in \eqn{eq:initial} isolates the label effect. The resulting forces are 1.432 for original labels and 2.163 for IDN30. Across windows, larger fitted length coefficients coincide with smaller forces in all three runs (Figure~\ref{fig:feedback}). Mean force remains positive in every window. Because we estimate slope and force on the same batches, these correlations capture concurrent variation.

\begin{figure}[!htbp]
\centering
\includegraphics[width=\linewidth,trim={0bp 16bp 0bp 9bp},clip]{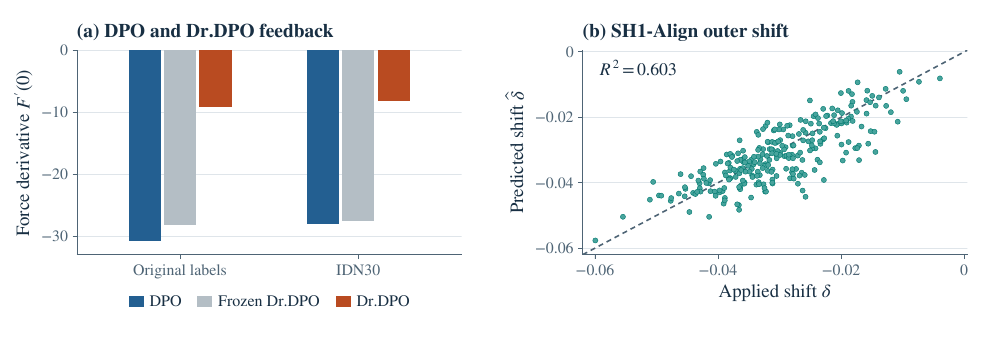}
\caption{\textbf{Two predictions along the length coordinate.} (a) All three derivatives are evaluated at the same Dr.DPO states for each label stream. We assign uniform weights, freeze the current Dr.DPO weights, or allow those weights to respond to the displacement. (b) Each point represents one outer update. The prediction uses historical training records and current outer-batch lengths. The dashed line denotes equality.}
\label{fig:transfer}
\end{figure}

\lead{Attenuation under margin weighting}
At the same Dr.DPO states, we evaluate uniform DPO and Dr.DPO with frozen or adaptive weights. In each run through step 2,901, we average \eqn{eq:variance} over 22,408 groups of four ($\beta'=1$). Recomputing the weights changes the mean derivative from $-28.21$ to $-9.17$ on original labels and from $-27.63$ to $-8.20$ on IDN30. The variance term offsets 67.51\% and 70.31\% of the frozen-weight slopes. Uniform DPO yields $-30.81$ and $-28.05$ (Figure~\ref{fig:transfer}a). In all 28 windows of both runs, the mean Dr.DPO slope lies between the uniform slope and zero.

\lead{Predicting the outer equilibrium}
Across 270 SH1-Align updates, \eqn{eq:predictmeta} predicts the outer root with $R^2=0.601$ and the shift with $R^2=0.603$ (Figure~\ref{fig:transfer}b), relative to each target mean. Predicting the root directly rules out attributing the fit solely to the history term $\db$ shared by both shifts.

\layoutbreak
\subsection{Margin-based reweighting with SDR}\label{sec:results-sdr}
Dr.DPO and SDR both use $g=\sigma$ and eight groups of four per batch. SDR uses only IDN30 pairs for all 2,801 updates. The model used to construct IDN30 plays no role in weighting.

\begin{table}[!htbp]
\centering
\caption{\textbf{SDR on IDN30.} Groups follow the original label. Margin AUC uses raw $m$ even when SDR weights by $s$. Tokens are mean generated lengths across 800 prompts.}
\label{tab:sdr}
\small
\begin{tabular*}{\linewidth}{@{\extracolsep{\fill}}lrrrrr@{}}
\toprule
 & \multicolumn{2}{c}{Original short} & \multicolumn{1}{c}{Original long} & \multicolumn{2}{c}{Generation}\\
\cmidrule(lr){2-3}\cmidrule(lr){4-4}\cmidrule(l){5-6}
Method & Margin AUC & Weight AUC & Weight AUC & Tokens & Win rate\\
\midrule
Dr.DPO & 0.234 & 0.266 & 0.942 & 58.97 & 42.79\%\\
SDR & 0.626 & \textbf{0.687} & 0.750 & 46.39 & \textbf{51.44\%}\\
\bottomrule
\end{tabular*}
\end{table}

\lead{Where the reversal starts}
Among originally short preferences, the Dr.DPO margin already favors flips (AUC 0.234). At the same policy states, replacing $m$ with the historical residual $s$ raises score AUC to 0.598. Recomputing the local denominators raises weight AUC from 0.266 to 0.587.

\lead{What changes after training}
On the separately trained SDR trajectory, original-short weight AUC reaches 0.687 (Table~\ref{tab:sdr}). It exceeds 0.5 in the final 24 windows, whereas Dr.DPO remains below 0.5 in all 28. Over steps 2,401--2,900, the fitted slope falls from 0.1203 to 0.0255. The trade-off in \eqn{eq:twoshort} appears among originally long preferences, for which the length component helps identify intact pairs: weight AUC falls from 0.942 to 0.750.

Against the common reference, SDR improves the win rate over Dr.DPO by 8.66 percentage points (paired 95\% interval $[4.69,12.66]$, from unrounded rates). SDR's own interval of $[48.20,54.71]\%$ includes parity.

\subsection{Meta-learned reweighting with SH1-Align}\label{sec:results-align}
\lead{The shared-network comparison}
Our primary baseline is a simplified shared network inspired by \emph{Aligner, Diagnose Thyself}~\cite{li2026aligner}. It receives the margin (equivalent to the DPO loss) and the full-sequence log-perplexity difference, including the prompt. We omit the confidence feature. The two-network baseline uses the same inputs and supervision, with one network per length direction.

SH1-Align uses one shared network. It receives the sum and difference of implicit rewards and the response-only log-perplexity difference. Four experts use the same inputs. A fixed gate mixes two experts per direction using the percentile of the current response-only difference in that direction's step-100 calibration set. Only SH1-Align shifts the outer loss.

All networks have two hidden layers (64 and 16 units), SiLU activations, and a sigmoid output. We normalize by direction within each batch of 32. Every tenth step, we perform a clipped virtual Adam update, evaluate the candidate on 256 supervised pairs, and use meta-level Adam at $10^{-3}$. SH1-Align targets a zero root for ten meta-updates, then begins alignment at step 210 with history from steps 110--209.

\lead{An informative input and a reversed ranking}
On observed-short pairs, the input margin has an AUC above 0.72 in all three baselines, yet every learned weight ranking favors flips (Table~\ref{tab:align}). Each has weight AUC below 0.5 in 25 of 28 windows.

The 461 equal-gap comparisons span 264 batches. The two-network model reverses 340 of the 344 orderings its margin gets right.

What happens when the input signal agrees across models? In 296 of 461 cases, \emph{all four models} assign the intact pair the higher margin. On these comparisons, the shared network reverses 146 orderings, the two-network model 296, and the four experts 220. \textbf{SH1-Align reverses only nine.} These counts condition on margin agreement. Comparisons can reuse pairs within a batch.

\layoutbreak
\begin{table}[!htbp]
\centering
\caption{\textbf{An informative input can still yield reversed weights.} The first two AUC columns compare the margin and learned weight on the same observed-short pairs in IDN30. Split decisions count as half a win.}
\label{tab:align}
\small
\begin{tabular*}{\linewidth}{@{\extracolsep{\fill}}lrrrr@{}}
\toprule
 & \multicolumn{2}{c}{Observed short} & \multicolumn{1}{c}{Observed long} & Generation\\
\cmidrule(lr){2-3}\cmidrule(lr){4-4}\cmidrule(l){5-5}
Method & Margin AUC & Weight AUC & Weight AUC & Win rate\\
\midrule
One shared network & 0.729 & 0.458 & 0.681 & 34.69\%\\
Two networks & 0.739 & 0.261 & 0.749 & 40.15\%\\
Four experts (fixed gate) & 0.735 & 0.349 & 0.679 & 33.00\%\\
\addlinespace[2pt]
SH1-Align & 0.738 & \textbf{0.742} & 0.722 & \textbf{43.54\%}\\
\bottomrule
\end{tabular*}
\end{table}

\lead{Local response to the margin}
Holding other inputs, routing, and mixing fixed, we evaluate $\partial h/\partial m$ at logged inputs from steps 2,402--2,901. The derivative is negative at all 5,238 short-side points for both the two-network and four-expert models. Of 10,263 long-side points, it is positive at all 10,263 for the two-network model and 10,258 for the four-expert model, consistent with \secref{sec:conflict}.

\lead{Alignment and generation}
Across the same 270 virtual candidates, the outer force opposes the current weighted training force 160 times before shifting and 109 after. This comparison uses the current batch, which is absent from the historical target. With SH1-Align, weight AUC exceeds 0.5 on both sides in all 28 windows. Over steps 2,401–2,900, its observed-short weight AUC reaches 0.742, close to the input margin AUC of 0.738 and above the shared baseline's 0.458.

Against the common reference, SH1-Align gains 8.85 percentage points over the shared baseline (paired 95\% interval $[5.30,12.39]$), 3.39 over the two-network baseline, and 10.54 over the four-expert baseline.

\section{Discussion and Conclusion}\label{sec:discussion}
An implicit reward margin can distinguish flipped preferences even when learned weights favor them. The policy--label disagreement that exposes a flip also gives it a large residual, making the update attractive when the outer loss favors brevity. Under a margin-increasing rule, failure can arise earlier: a policy preference for length can make a flip appear plausible before weighting.

\lead{Origins of the linear term}
For per-token implicit rewards $a_i$ (chosen) and $b_i$ (rejected),
\[
 m_i=\tfrac12(a_i+b_i)x_i+\tfrac12(a_i-b_i)(n_i^++n_i^-) .
\]
A nearly constant average reward per token would generate a linear term through accumulation. Correlations between the second term and $x_i$ could also contribute to the fitted slope. Distinguishing these explanations requires separating token accumulation from content, difficulty, and stopping behavior. The projection alone cannot resolve this question.

\lead{Scope}
We study one task, one model, and one seed. Training windows are dependent, and the supervised pool overlaps the training stream. Intervals are conditional on the trained policies and recorded judgments. A flipped pair with lower $w_i$ can still have larger $w_iq_i$, and the length force captures only one direction of an update. Generation quality therefore requires separate evaluation.

Comparing the margin with the weight on the same examples helps localize the reversal. SDR intervenes at the weighting score, whereas SH1-Align changes what the weighting network gains by favoring a flipped pair.

\section*{Acknowledgments}
\begingroup
\small
The authors used OpenAI's ChatGPT to assist with the organization, drafting, and revision of the manuscript, as well as the preparation of code for data analysis and visualization. The authors take full responsibility for the content of this work.\par
\endgroup

\clearpage
\begingroup
\small
\setlength{\bibsep}{4pt plus 1pt minus 1pt}
\interlinepenalty=10000 

\def\urlhost#1://#2/#3\relax{#2}
\renewcommand{\url}[1]{\href{#1}{\textsf{\urlhost#1/\relax}}}
\providecommand{\doi}[1]{\href{https://doi.org/#1}{doi:\,#1}}
\bibliographystyle{unsrtnat}
\bibliography{references}

@inproceedings{stiennon2020summarize,
  author = {Stiennon, Nisan and Ouyang, Long and Wu, Jeffrey and Ziegler, Daniel and Lowe, Ryan and Voss, Chelsea and Radford, Alec and Amodei, Dario and Christiano, Paul F.},
  title = {Learning to Summarize with Human Feedback},
  year = {2020},
  booktitle = {Advances in Neural Information Processing Systems},
  volume = {33},
  pages = {3008--3021},
  eprint = {2009.01325},
  archivePrefix = {arXiv},
  url = {https://proceedings.neurips.cc/paper/2020/hash/1f89885d556929e98d3ef9b86448f951-Abstract.html}
}

@inproceedings{singhal2024long,
  author = {Singhal, Prasann and Goyal, Tanya and Xu, Jiacheng and Durrett, Greg},
  title = {A Long Way to Go: Investigating Length Correlations in {RLHF}},
  year = {2024},
  booktitle = {First Conference on Language Modeling},
  eprint = {2310.03716},
  archivePrefix = {arXiv},
  url = {https://proceedings.colm.cc/paper_files/paper/2024/hash/5c7024041be305c94d7311cfcc53d93e-Abstract-Conference.html}
}

@inproceedings{park2024disentangling,
  author = {Park, Ryan and Rafailov, Rafael and Ermon, Stefano and Finn, Chelsea},
  title = {Disentangling Length from Quality in Direct Preference Optimization},
  year = {2024},
  booktitle = {Findings of the Association for Computational Linguistics: ACL 2024},
  publisher = {Association for Computational Linguistics},
  pages = {4998--5017},
  doi = {10.18653/v1/2024.findings-acl.297},
  eprint = {2403.19159},
  archivePrefix = {arXiv},
  url = {https://aclanthology.org/2024.findings-acl.297/}
}

@inproceedings{rafailov2023dpo,
  author = {Rafailov, Rafael and Sharma, Archit and Mitchell, Eric and Manning, Christopher D. and Ermon, Stefano and Finn, Chelsea},
  title = {Direct Preference Optimization: Your Language Model is Secretly a Reward Model},
  year = {2023},
  booktitle = {Advances in Neural Information Processing Systems},
  volume = {36},
  pages = {53728--53741},
  doi = {10.52202/075280-2338},
  eprint = {2305.18290},
  archivePrefix = {arXiv},
  url = {https://proceedings.neurips.cc/paper_files/paper/2023/hash/a85b405ed65c6477a4fe8302b5e06ce7-Abstract.html}
}

@inproceedings{dubois2024length,
  author = {Dubois, Yann and Liang, Percy and Hashimoto, Tatsunori B.},
  title = {Length-Controlled {AlpacaEval}: A Simple Debiasing of Automatic Evaluators},
  year = {2024},
  booktitle = {First Conference on Language Modeling},
  url = {https://proceedings.colm.cc/paper_files/paper/2024/hash/bb364b98b8c1fa805b020dd79482b293-Abstract-Conference.html}
}

@inproceedings{meng2024simpo,
  author = {Meng, Yu and Xia, Mengzhou and Chen, Danqi},
  title = {{SimPO}: Simple Preference Optimization with a Reference-Free Reward},
  year = {2024},
  booktitle = {Advances in Neural Information Processing Systems},
  volume = {37},
  pages = {124198--124235},
  doi = {10.52202/079017-3946},
  eprint = {2405.14734},
  archivePrefix = {arXiv},
  url = {https://proceedings.neurips.cc/paper_files/paper/2024/hash/e099c1c9699814af0be873a175361713-Abstract.html}
}

@inproceedings{lu2024sampo,
  author = {Lu, Junru and Li, Jiazheng and An, Siyu and Zhao, Meng and He, Yulan and Yin, Di and Sun, Xing},
  title = {Eliminating Biased Length Reliance of Direct Preference Optimization via Down-Sampled {KL} Divergence},
  year = {2024},
  booktitle = {Proceedings of the 2024 Conference on Empirical Methods in Natural Language Processing},
  publisher = {Association for Computational Linguistics},
  pages = {1047--1067},
  doi = {10.18653/v1/2024.emnlp-main.60},
  url = {https://aclanthology.org/2024.emnlp-main.60/}
}

@inproceedings{huang2025calibration,
  author = {Huang, Zeyu and Qiu, Zihan and Wang, Zili and Ponti, Edoardo M. and Titov, Ivan},
  title = {Post-hoc Reward Calibration: A Case Study on Length Bias},
  year = {2025},
  booktitle = {Thirteenth International Conference on Learning Representations},
  eprint = {2409.17407},
  archivePrefix = {arXiv},
  url = {https://proceedings.iclr.cc/paper_files/paper/2025/hash/5d50c76fdf75c24ece568fc84a7125fb-Abstract-Conference.html}
}

@inproceedings{zhang2026selection,
  author = {Zhang, Jia and Liu, Yao and Zhang, Chen-Xi and Liu, Yi and Jin, Yi-Xuan and Guo, Lan-Zhe and Li, Yu-Feng},
  title = {Data Selection for {LLM} Alignment Using Fine-Grained Preferences},
  year = {2026},
  booktitle = {Fourteenth International Conference on Learning Representations},
  url = {https://proceedings.iclr.cc/paper_files/paper/2026/file/bcf4ca90a8d405201d29dd47d75ac896-Paper-Conference.pdf}
}

@inproceedings{moya2026spurious,
  author = {Moya, Christian and Semendinger, Alex and Lin, Guang and Thornley, Elliott},
  title = {Spurious Correlation Learning in Preference Optimization: Mechanisms, Consequences, and Mitigation via Tie Training},
  year = {2026},
  booktitle = {Proceedings of the 43rd International Conference on Machine Learning},
  series = {Proceedings of Machine Learning Research},
  volume = {306},
  publisher = {PMLR},
  pages = {90714--90761},
  eprint = {2605.11134},
  archivePrefix = {arXiv},
  url = {https://proceedings.mlr.press/v306/moya26a.html}
}

@inproceedings{raychowdhury2024rdpo,
  author = {{Ray Chowdhury}, Sayak and Kini, Anush and Natarajan, Nagarajan},
  title = {Provably Robust {DPO}: Aligning Language Models with Noisy Feedback},
  year = {2024},
  booktitle = {Proceedings of the 41st International Conference on Machine Learning},
  series = {Proceedings of Machine Learning Research},
  volume = {235},
  publisher = {PMLR},
  pages = {42258--42274},
  eprint = {2403.00409},
  archivePrefix = {arXiv},
  url = {https://proceedings.mlr.press/v235/ray-chowdhury24a.html}
}

@article{xu2026fadpo,
  author = {Xu, Yifan and Ye, Xichen and Chen, Yifan and Zhang, Qiaosheng},
  title = {When Human Preferences Flip: An Instance-Dependent Robust Loss for {RLHF}},
  year = {2026},
  journal = {Proceedings of the AAAI Conference on Artificial Intelligence},
  pages = {38057--38065},
  doi = {10.1609/aaai.v40i44.41143},
  eprint = {2512.00709},
  archivePrefix = {arXiv},
  volume = {40},
  number = {44},
  url = {https://ojs.aaai.org/index.php/AAAI/article/view/41143}
}

@inproceedings{wu2025drdpo,
  author = {Wu, Junkang and Xie, Yuexiang and Yang, Zhengyi and Wu, Jiancan and Chen, Jiawei and Gao, Jinyang and Ding, Bolin and Wang, Xiang and He, Xiangnan},
  title = {Towards Robust Alignment of Language Models: Distributionally Robustifying Direct Preference Optimization},
  year = {2025},
  booktitle = {Thirteenth International Conference on Learning Representations},
  eprint = {2407.07880},
  archivePrefix = {arXiv},
  url = {https://proceedings.iclr.cc/paper_files/paper/2025/hash/294fd30f8cbb89ce328d5a01fef47fb4-Abstract-Conference.html}
}

@inproceedings{liang2025ropo,
  author = {Liang, Xize and Chen, Chao and Qiu, Shuang and Wang, Jie and Wu, Yue and Fu, Zhihang and Chen, Hanzhu and Wu, Feng and Ye, Jieping},
  title = {{ROPO}: Robust Preference Optimization for Large Language Models},
  year = {2025},
  booktitle = {Proceedings of the 42nd International Conference on Machine Learning},
  series = {Proceedings of Machine Learning Research},
  volume = {267},
  publisher = {PMLR},
  pages = {37131--37161},
  eprint = {2404.04102},
  archivePrefix = {arXiv},
  url = {https://proceedings.mlr.press/v267/liang25d.html}
}

@inproceedings{xu2025mwpo,
  author = {Xu, Shiyue and Zhang, Fu and Cheng, Jingwei and Zhou, Linfeng},
  title = {{MWPO}: Enhancing {LLMs} Performance through Multi-Weight Preference Strength and Length Optimization},
  year = {2025},
  booktitle = {Findings of the Association for Computational Linguistics: ACL 2025},
  publisher = {Association for Computational Linguistics},
  pages = {20566--20581},
  doi = {10.18653/v1/2025.findings-acl.1057},
  url = {https://aclanthology.org/2025.findings-acl.1057/}
}

@inproceedings{chen2025dice,
  author = {Chen, Changyu and Liu, Zichen and Du, Chao and Pang, Tianyu and Liu, Qian and Sinha, Arunesh and Varakantham, Pradeep and Lin, Min},
  title = {Bootstrapping Language Models with {DPO} Implicit Rewards},
  year = {2025},
  booktitle = {Thirteenth International Conference on Learning Representations},
  eprint = {2406.09760},
  archivePrefix = {arXiv},
  url = {https://proceedings.iclr.cc/paper_files/paper/2025/hash/8c4de96b9169aa869cc102afe31055e8-Abstract-Conference.html}
}

@inproceedings{ko2025sera,
  author = {Ko, Jongwoo and Dingliwal, Saket and Ganesh, Bhavana and Sengupta, Sailik and Bodapati, Sravan Babu and Galstyan, Aram},
  title = {{SeRA}: Self-Reviewing and Alignment of {LLMs} using Implicit Reward Margins},
  year = {2025},
  booktitle = {Thirteenth International Conference on Learning Representations},
  eprint = {2410.09362},
  archivePrefix = {arXiv},
  url = {https://proceedings.iclr.cc/paper_files/paper/2025/hash/fdcf2565ea86530d65b3622c06d90841-Abstract-Conference.html}
}

@misc{cho2026gapo,
  author = {Cho, Youngjae and Kim, Jongsuk and Kim, Ji-Hoon},
  title = {Learning Where It Matters: Geometric Anchoring for Robust Preference Alignment},
  year = {2026},
  howpublished = {arXiv preprint arXiv:2602.04909v5},
  eprint = {2602.04909v5},
  archivePrefix = {arXiv},
  note = {Accepted at {NeurIPS} 2026 according to the authors},
  url = {https://arxiv.org/abs/2602.04909v5}
}

@inproceedings{cho2026plcdpo,
  author = {Cho, Boryeong and Ahn, Sumyeong and Yun, Se-Young},
  title = {{PLC-DPO}: Posterior Label Correction in Noisy and Ambiguous Preference Optimization},
  year = {2026},
  booktitle = {Findings of the Association for Computational Linguistics: EMNLP 2026},
  publisher = {Association for Computational Linguistics},
  pages = {40467--40489},
  doi = {10.18653/2026.findings-emnlp.1899},
  eprint = {2608.30597},
  archivePrefix = {arXiv},
  url = {https://aclanthology.org/2026.findings-emnlp.1899/}
}

@inproceedings{ren2018reweight,
  author = {Ren, Mengye and Zeng, Wenyuan and Yang, Bin and Urtasun, Raquel},
  title = {Learning to Reweight Examples for Robust Deep Learning},
  year = {2018},
  booktitle = {Proceedings of the 35th International Conference on Machine Learning},
  series = {Proceedings of Machine Learning Research},
  volume = {80},
  publisher = {PMLR},
  pages = {4334--4343},
  eprint = {1803.09050},
  archivePrefix = {arXiv},
  url = {https://proceedings.mlr.press/v80/ren18a.html}
}

@inproceedings{shu2019metaweight,
  author = {Shu, Jun and Xie, Qi and Yi, Lixuan and Zhao, Qian and Zhou, Sanping and Xu, Zongben and Meng, Deyu},
  title = {{Meta-Weight-Net}: Learning an Explicit Mapping For Sample Weighting},
  year = {2019},
  booktitle = {Advances in Neural Information Processing Systems},
  volume = {32},
  pages = {1917--1928},
  eprint = {1902.07379},
  archivePrefix = {arXiv},
  url = {https://proceedings.neurips.cc/paper_files/paper/2019/hash/e58cc5ca94270acaceed13bc82dfedf7-Abstract.html}
}

@article{shu2023cmw,
  author = {Shu, Jun and Yuan, Xiang and Meng, Deyu and Xu, Zongben},
  title = {{CMW-Net}: Learning a Class-Aware Sample Weighting Mapping for Robust Deep Learning},
  year = {2023},
  journal = {IEEE Transactions on Pattern Analysis and Machine Intelligence},
  pages = {11521--11539},
  doi = {10.1109/TPAMI.2023.3271451},
  eprint = {2202.05613},
  archivePrefix = {arXiv},
  volume = {45},
  number = {10},
  url = {https://doi.org/10.1109/TPAMI.2023.3271451}
}

@inproceedings{li2026aligner,
  author = {Li, Mengyang and Zhao, Pinlong and Zhang, Zhong},
  title = {Aligner, Diagnose Thyself: A Meta-Learning Paradigm for Fusing Intrinsic Feedback in Preference Alignment},
  year = {2026},
  booktitle = {Fourteenth International Conference on Learning Representations},
  url = {https://proceedings.iclr.cc/paper_files/paper/2026/hash/a899a801fab59f14777fcc08842b6fc5-Abstract-Conference.html}
}

@misc{qu2026pacmr,
  author = {Qu, Hua and Li, Yifan and Yuan, Xiaodong},
  title = {Metadata-Free Meta-Reweighted Direct Preference Optimization under Noisy Preference Labels},
  year = {2026},
  howpublished = {arXiv preprint arXiv:2607.09796},
  eprint = {2607.09796},
  archivePrefix = {arXiv},
  url = {https://arxiv.org/abs/2607.09796}
}

@inproceedings{li2026metapo,
  author = {Li, Mengyang and Zhou, Xudong and Zhao, Pinlong},
  title = {Learning Temporally-Aware Sample Weights for Preference Optimization},
  year = {2026},
  booktitle = {Findings of the Association for Computational Linguistics: ACL 2026},
  publisher = {Association for Computational Linguistics},
  pages = {12361--12377},
  doi = {10.18653/v1/2026.findings-acl.601},
  url = {https://aclanthology.org/2026.findings-acl.601/}
}

@article{bradley1952rank,
  author = {Bradley, Ralph Allan and Terry, Milton E.},
  title = {Rank Analysis of Incomplete Block Designs: The Method of Paired Comparisons},
  year = {1952},
  journal = {Biometrika},
  pages = {324--345},
  doi = {10.1093/biomet/39.3-4.324},
  volume = {39},
  number = {3/4},
  url = {https://doi.org/10.1093/biomet/39.3-4.324}
}

@article{li2023tilted,
  author = {Li, Tian and Beirami, Ahmad and Sanjabi, Maziar and Smith, Virginia},
  title = {On Tilted Losses in Machine Learning: Theory and Applications},
  journal = {Journal of Machine Learning Research},
  year = {2023},
  volume = {24},
  number = {142},
  pages = {1--79},
  url = {https://www.jmlr.org/papers/v24/21-1095.html}
}

@misc{openai2020comparisons,
  author = {{OpenAI}},
  title = {{Summarize from Feedback}: Human Comparison Data},
  year = {2020},
  howpublished = {Hugging Face},
  note = {Dataset accompanying Stiennon et al. (2020), comparisons configuration. Accessed 2026-12-12},
  url = {https://huggingface.co/datasets/openai/summarize_from_feedback}
}

@misc{trl2024tldr,
  author = {{trl-internal-testing}},
  title = {{TL;DR} Preference Dataset in {TRL} Style},
  year = {2024},
  howpublished = {Hugging Face},
  note = {Dataset card, prompt/chosen/rejected conversion of OpenAI comparisons. Accessed 2026-12-12},
  url = {https://huggingface.co/datasets/trl-internal-testing/tldr-preference-trl-style}
}

@misc{meta2023llama2card,
  author = {{Meta AI}},
  title = {{Llama 2} Model Card: {Llama-2-7b-hf}},
  year = {2023},
  howpublished = {Hugging Face},
  note = {Base model family. Accessed 2026-12-12},
  url = {https://huggingface.co/meta-llama/Llama-2-7b-hf}
}

@inproceedings{hu2022lora,
  author = {Hu, Edward J. and Shen, Yelong and Wallis, Phillip and Allen-Zhu, Zeyuan and Li, Yuanzhi and Wang, Shean and Wang, Lu and Chen, Weizhu},
  title = {{LoRA}: Low-Rank Adaptation of Large Language Models},
  booktitle = {Tenth International Conference on Learning Representations},
  year = {2022},
  eprint = {2106.09685},
  archivePrefix = {arXiv},
  url = {https://arxiv.org/abs/2106.09685}
}
\endgroup
\end{document}